\documentclass{article}
\usepackage{caption}
\usepackage{spconf,amsmath,graphicx}
\usepackage {xcolor}
\usepackage{booktabs}
\usepackage{enumitem}
\usepackage{booktabs}
\usepackage{cuted}
\usepackage{url}

\newcommand{\fref}[1]{Fig.~\ref{#1}}

\usepackage{xcolor}
\newcounter{todos}
\AtEndDocument{\ifnum\value{todos}>0 \PackageWarning{TODOS}{There are \arabic{todos} todos left in this paper! Fix them before submitting the paper!} \fi}

\makeatletter
\DeclareRobustCommand\onedot{\futurelet\@let@token\@onedot}
\def\@onedot{\ifx\@let@token.\else.\null\fi\xspace}

\makeatother

\title{Photometric stereo prior boosted sparse multi-view stereo}
\name{Jilong Zhang$^{1}$, Songyun Yang$^{1}$, Yufei Han$^{1}$, Zhanyu Ma$^{1}$, Heng Guo$^{1,2*}$\thanks{* corresponding author.}}
\address{$^{1}$Beijing University of Posts and Telecommunications\\
$^{2}$Xiong'an Aerospace Information Research Institute}

\makeatletter
\def\ps@arxivfirst{%
  \let\@oddhead\@empty
  \let\@evenhead\@empty
  \def\@oddfoot{\parbox[b]{\textwidth}{\fontsize{8}{9.3}\selectfont
    \textcopyright\ 2026 IEEE. Personal use of this material is permitted.
    Permission from IEEE must be obtained for all other uses, in any current or future media,
    including reprinting/republishing this material for advertising or promotional purposes,
    creating new collective works, for resale or redistribution to servers or lists,
    or reuse of any copyrighted component of this work in other works.\par
    Author accepted manuscript. Published in the 2026 IEEE International Conference on Image Processing (ICIP).\par
    DOI: \url{https://doi.org/10.1109/ICIP61757.2026.11630393}}}%
  \let\@evenfoot\@oddfoot
}
\makeatother
\begin{document}
\maketitle
\thispagestyle{arxivfirst}
\begin{abstract}
Sparse multi-view stereo~(MVS) often suffers from severe artifacts due to the limited number of viewpoints. In contrast, multi-view photometric stereo~(MVPS) can recover detailed surface geometry under sparse views by exploiting illumination variations, but its reliance on multi-illumination inputs limits practical use. This paper bridges these two paradigms by converting an MVS input into an MVPS-compatible setting via virtual illumination, enabling photometric stereo priors to enhance sparse-view reconstruction. The proposed two-stage framework first estimates surface bidirectional reflectance distribution function parameters from sparse-view images using an inverse neural rendering module. Based on these estimates, a multi-illumination rendering module synthesizes images under varying lighting conditions, which are processed by a pretrained photometric stereo network to infer detail-rich normal maps. These normals are then used to refine surface material properties and fine-scale geometry. Experiments on synthetic datasets show that the proposed method achieves competitive reconstruction accuracy and obtains the best CD on most tested objects, while real-world qualitative results indicate improved fine-detail preservation compared with the base sparse-view inverse-rendering solution. Code is available at \url{https://github.com/jeromezjl/icip2026}.
\end{abstract}

\section{Introduction}
\label{sec:intro}

This work leverages MVPS cues to improve sparse-view MVS without requiring multi-illumination capture, aiming to enhance geometric reconstruction while preserving the simplicity of standard MVS acquisition.

In contrast, multi-view photometric stereo~(MVPS) is widely recognized for its strong capability in estimating both surface geometry and reflectance properties. Methods such as SuperNormal~\cite{cao2024supernormal} and RNb-NeuS~\cite{brument2024rnb} demonstrate that, by exploiting per-view multi-illumination inputs, MVPS can achieve high-quality shape and BRDF estimation even when the number of viewpoints is sparse. Illumination variation provides strong constraints for disentangling lighting, reflectance, and geometry. Nevertheless, the reliance on real multi-illumination capture significantly limits the practicality of MVPS compared with standard MVS, as it increases acquisition complexity and restricts deployment in many real-world scenarios.

\begin{figure}[t]
  \centering
  \includegraphics[width=8.5cm]{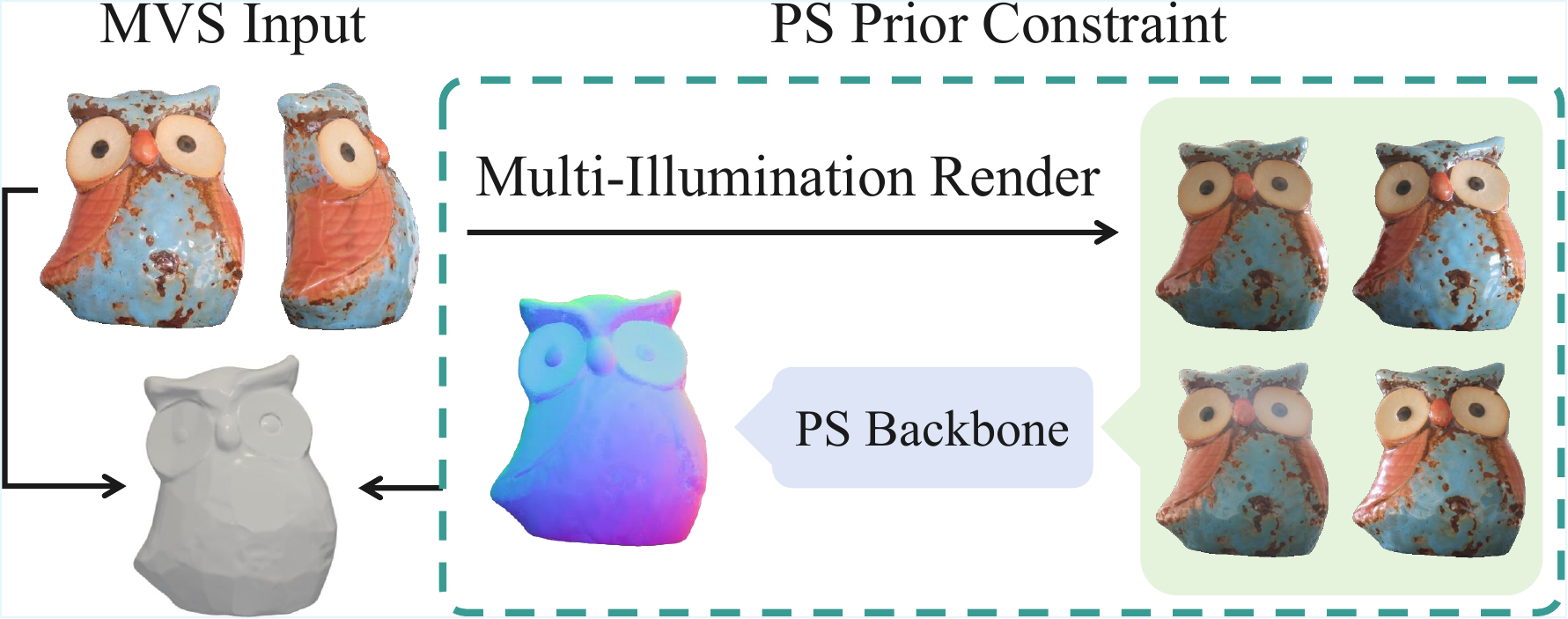}
  \caption{The proposed method leverages virtual multi-illumination images and photometric-stereo normal priors to refine fine-scale geometry from sparse multi-view inputs.}
  \label{fig:teaser}
\end{figure}

This work leverages the strengths of MVPS to enhance MVS without requiring multi-illumination image capture. The goal is to improve geometric reconstruction quality, particularly under sparse-view input, while preserving the simplicity of standard MVS acquisition. Fig.~\ref{fig:teaser} illustrates the key insight: multi-illumination observations can be generated virtually from the coarse geometry and surface reflectance estimated by MVS. Based on these estimates, virtual multi-illumination images are synthesized and used as input to learning-based photometric stereo methods, such as SDM-UniPS~\cite{ikehata2023sdmunips}, to recover high-quality surface normals. These normals are then employed to refine geometric estimation within the MVS framework, resulting in more detail-preserving reconstructions.

\begin{figure*}
  \centering
  \includegraphics[width=\textwidth]{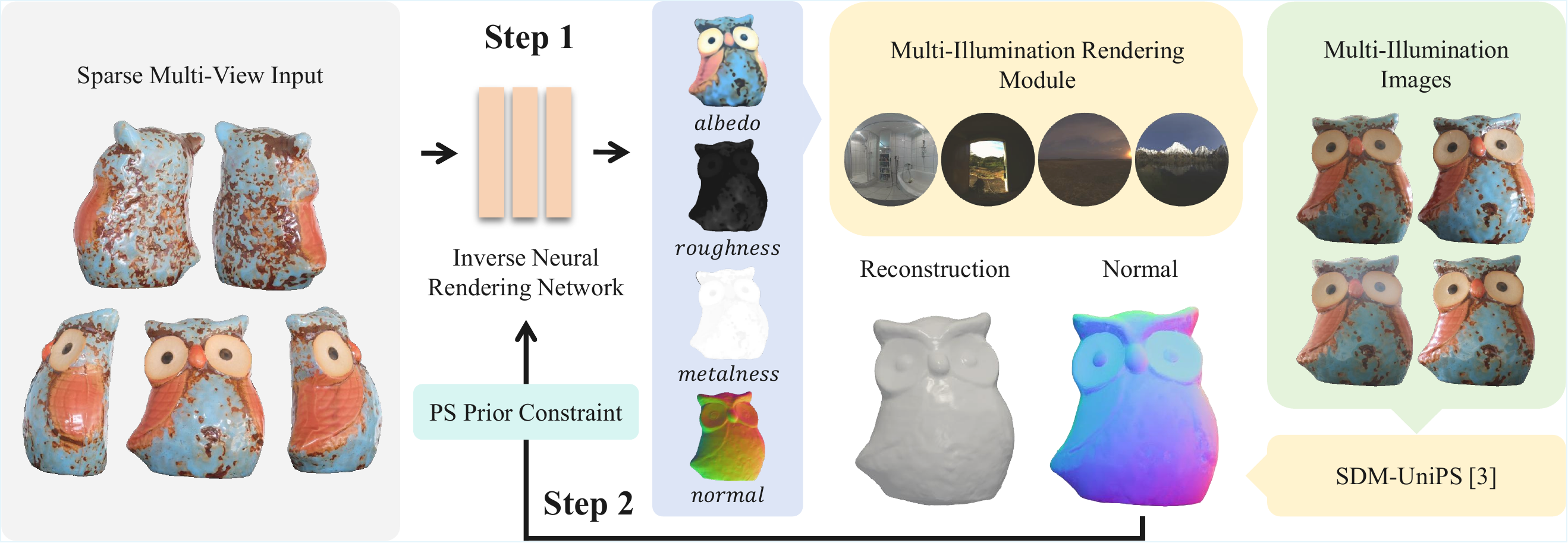}
  \captionof{figure}{Pipeline of the proposed method. Surface geometry and reflectance properties are first recovered from sparse multi-view images using an inverse neural rendering module~(\textbf{Sec.~3.1}). A multi-illumination rendering module~(\textbf{Sec.~3.2}) then synthesizes images under varying lighting conditions based on the estimated shape and reflectance. Finally, a pretrained photometric stereo network~(\emph{e.g.}, SDM-UniPS~\cite{ikehata2023sdmunips}) predicts surface normals as priors~(\textbf{Sec.~3.3}) for further shape refinement.}
  \label{fig:net_work_frame}
\end{figure*}

\noindent The main contributions are summarized as follows:
\begin{itemize}[left=0pt, itemsep=0pt, topsep=0pt, partopsep=0pt, parsep=0pt]
  \item A framework is proposed to leverage photometric stereo priors for sparse-view MVS without requiring real multi-illumination image capture.
  \item A virtual multi-illumination generation strategy is introduced based on MVS-estimated geometry and reflectance, enabling the effective use of photometric stereo priors.
  \item Synthetic experiments show competitive reconstruction accuracy, while real-world qualitative examples indicate improved fine-detail preservation under sparse-view settings.
\end{itemize}

\section{Related Work}
We briefly review multiview stereo and multiview photometric stereo.

\subsection{Multiview Stereo}
Classical MVS pipelines, such as COLMAP~\cite{schonberger2016structure}, typically rely on Structure from Motion and require reliable feature correspondences across views. In recent years, reconstruction techniques based on differentiable volume rendering and neural implicit surface representations have made significant progress. Notable works in this direction include NeuS~\cite{wang2021neus} and VolSDF~\cite{yariv2021volume}, which optimize implicit surface representations under rendering-consistency constraints and improve geometric reconstruction quality. For surfaces with complex reflectance properties, particularly those with strong specular reflections, several methods have been proposed to address the challenges posed by view-dependent appearance. For instance, Ref-NeuS~\cite{ge2023ref} and NeRO~\cite{Liu2023NeRO} introduce mechanisms such as integrated positional encoding to better disentangle shape, reflectance, and illumination, thereby mitigating the negative influence of specular highlights on geometry estimation. Other works, such as PET-NeuS~\cite{wang2023pet} and Neuralangelo~\cite{li2023neuralangelo}, combine hash-grid representations with tri-plane encodings or coarse-to-fine optimization strategies to improve the recovery of fine geometric details. Efficiency-oriented methods such as NeuS2~\cite{wang2023neus2} further accelerate neural reconstruction or rendering through optimized representations, but these advances are orthogonal to the focus of this paper, namely incorporating photometric-stereo priors for sparse-view geometry refinement.

\subsection{Multiview Photometric Stereo} 
Compared with MVS, MVPS is recognized for its ability to recover fine-grained surface geometry and reflectance information. PS-NeRF~\cite{yang2022ps} estimates normals from multi-light images and uses them to regularize neural radiance field optimization; UA-MVPS~\cite{kaya2022uncertainty} further introduces uncertainty modeling to handle unreliable surface estimates. Meanwhile, to obtain illumination-induced constraints under more practical capture conditions, approaches such as VMINer~\cite{vminer} employ cross-view flash and no-flash image pairs to improve reconstruction accuracy without requiring per-view multi-light scanning. Generalizable learning-based solutions such as MVPSNet~\cite{zhao2023mvpsnet} predict depth and normals efficiently through training, thereby reducing the computational overhead and training time associated with per-scene neural optimization.

\section{Method}
\label{sec:format}
Fig.~\ref{fig:net_work_frame} illustrates the proposed framework. It estimates geometry and reflectance from sparse views, synthesizes multi-illumination images, and feeds them into a frozen photometric stereo network to obtain normal priors. Only the inverse neural rendering network is optimized.

\subsection{Inverse Neural Rendering}
\label{sec:inverse_neural_render}

For a surface point $p$ and an outgoing direction $\boldsymbol{\omega_o}$, the reflected radiance is
\begin{equation}
c(\boldsymbol{\omega_o})=\int_{\Omega} L(\boldsymbol{\omega_i})\, f(\boldsymbol{\omega_i},\boldsymbol{\omega_o})\,(\boldsymbol{\omega_i}\!\cdot\! \mathbf{n})\, d\boldsymbol{\omega_i} .
\label{eq:rendering_equation}
\end{equation}
Here $L(\boldsymbol{\omega_i})$ denotes the environmental illumination from incident direction $\boldsymbol{\omega_i}$, $f(\cdot)$ is the BRDF, and $\mathbf{n}$ is the surface normal.

A microfacet BRDF is adopted, and the reflected radiance is decomposed into diffuse and specular components:
\begin{equation}
c(\mathbf{\omega_o})=c_{\text{diffuse}}+c_{\text{specular}} .
\end{equation}
Specifically,
\begin{equation}
c_{\text{diffuse}}=\int_{\Omega}(1-m)\frac{a}{\pi}\,L(\boldsymbol{\omega_i})(\boldsymbol{\omega_i}\!\cdot\! \mathbf{n})\,d\boldsymbol{\omega_i} ,
\label{eq:diffuse_term}
\end{equation}
\begin{equation}
c_{\text{specular}}=\int_{\Omega}\frac{D\,F\,G}{4(\boldsymbol{\omega_i}\!\cdot\! \mathbf{n})(\boldsymbol{\omega_o}\!\cdot\! \mathbf{n})}\,L(\boldsymbol{\omega_i})(\boldsymbol{\omega_i}\!\cdot\! \mathbf{n})\,d\boldsymbol{\omega_i} .
\label{eq:specular_term}
\end{equation}
Here $a$ is the albedo, and $m$ is the metalness; $D$, $F$, and $G$ denote the normal distribution function~(NDF), the Fresnel term, and the geometric attenuation term, respectively.

Following the split-sum approximation introduced by Karis~\cite{karis2013real}, the specular term is factorized into a lighting-dependent convolution term and a BRDF-related term:
\begin{equation}
c_{\text{specular}} \approx
\underbrace{\int_{\Omega} L(\boldsymbol{\omega_i})\,D(\rho,\mathbf{t})\,d\boldsymbol{\omega_i}}_{L_{\text{specular}}}
\cdot
\underbrace{\int_{\Omega}\frac{D\,F\,G}{4(\boldsymbol{\omega_o}\!\cdot\! \mathbf{n})}\,d\boldsymbol{\omega_i}}_{M_{\text{specular}}}.
\label{eq:split_sum}
\end{equation}
Here $\rho$ is the roughness, $\mathbf{t}$ denotes a reflective-direction-related variable, $L_{\text{specular}}$ is the illumination integral under the NDF, and $M_{\text{specular}}$ is the BRDF integral term. Moreover, $M_{\text{specular}}$ is approximated as
\begin{equation}
M_{\text{specular}} = \big((1-m)\cdot 0.04 + m\cdot a\big)\cdot F_1 + F_2,
\label{eq:mspec_approx}
\end{equation}
where $F_1$ and $F_2$ are precomputed scalars depending on $(\rho,\boldsymbol{\omega_o},\mathbf{n})$.

The diffuse component can be written as
\begin{equation}
\begin{aligned}
c_{\text{diffuse}} &= a(1-m)\,L_{\text{diffuse}}, \\
L_{\text{diffuse}} &= \int_{\Omega} L(\boldsymbol{\omega_i})
\frac{\boldsymbol{\omega_i} \!\cdot\! \mathbf{n}}{\pi}\, d\boldsymbol{\omega_i} .
\end{aligned}
\label{eq:ldiffuse}
\end{equation}

Therefore, given the material parameters $(a,\rho,m)$, the key unknowns in rendering reduce to the two illumination integrals $L_{\text{diffuse}}$ and $L_{\text{specular}}$.

\subsection{Multi-Illumination Rendering Module}
\label{sec:multi_illumination_render}
\begin{figure}[htb]
\begin{minipage}[b]{1.0\linewidth}
  \centering
  \centerline{\includegraphics[width=8.5cm]{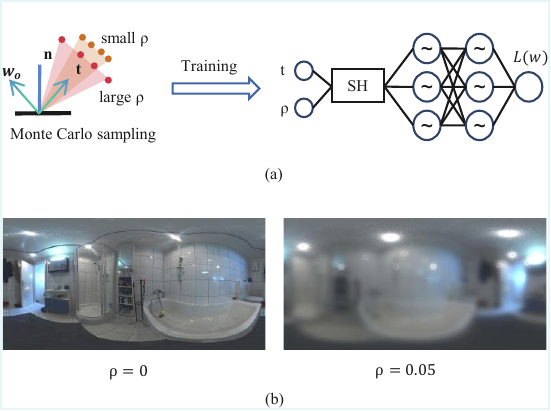}}
\end{minipage}
\caption{(a) Multi-illumination is encoded using a coordinate-based MLP. (b) Incident illumination under different surface roughness values.}
\label{fig:light_presentation}
\end{figure}

Directional inputs are encoded using spherical harmonics $\mathrm{SH}(\cdot)$, and the specular illumination integral is approximated with a Multi-Layer Perceptron (MLP):
\begin{equation}
\begin{aligned}
\mathrm{MLP}(\mathrm{SH}(\rho,\mathbf{t}))
&=
\int_{\Omega} L(\boldsymbol{\omega_i})\,D(\rho,\mathbf{t})\,d\boldsymbol{\omega_i} \\
&\approx
\frac{1}{N}\sum_{i=1}^{N} D(\rho,\mathbf{t})\,L(\boldsymbol{\omega_i}) ,
\end{aligned}
\label{eq:mlp_integral}
\end{equation}
where the right-hand side provides a Monte Carlo estimate used as supervision during training, and $N$ is the number of samples. For the diffuse integral, the same network interface is used by treating it as the special case $(\rho=1,\,\mathbf{t}=\mathbf{n})$.
Fig.~\ref{fig:light_presentation} illustrates the illumination representation and qualitative visualizations. This illumination representation is also applied to the subsequent NeRF-based reconstruction, enabling illumination switching during forward rendering.
With the pre-trained illumination representation, the fast rendering becomes

\begin{equation}
\label{eq:MLP}
\begin{aligned}
c(\boldsymbol{\omega_o})
&= a(1-m)\,\mathrm{MLP}(\mathrm{SH}(1,\mathbf{n})) \\
&\quad + M_{\text{specular}}\cdot \mathrm{MLP}(\mathrm{SH}(\rho,\mathbf{t})).
\end{aligned}
\end{equation}

This MLP inference replaces per-query Monte Carlo integration and substantially reduces computation. To support the boosted framework, four independent MLPs are trained corresponding to four environmental illuminations.

\subsection{Optimization with Photometric Stereo Prior}
\label{sec:boosted_framework}

The reconstruction is performed in two steps.

\textbf{Step 1: Sparse-view inverse neural rendering.}
NeRO~\cite{Liu2023NeRO} is employed to obtain an initial reconstruction, including coarse surface normals $\mathbf{n}$ and BRDF parameters: albedo $a$, roughness $\rho$, and metalness $m$. Due to the sparse-view setting, the reconstruction quality at this stage is typically limited.

\textbf{Step 2: Photometric stereo prior boosting.}
Using the Multi-Illumination Rendering Module (Sec.~\ref{sec:multi_illumination_render}), $K$ relit images are rendered under different environmental illuminations for each view. In practice, $K=4$ is used in all experiments, which provides a stable trade-off between the diversity of relighting cues and the reliability of the synthesized images.
The rendered images, together with the corresponding original input image, are fed into SDM-UniPS~\cite{ikehata2023sdmunips} to predict a refined normal map $\mathbf{n}_{\text{pred}}$.

A photometric-stereo normal prior is introduced by penalizing the discrepancy between the reconstructed geometric normals $\mathbf{n}$ and the predicted normals $\mathbf{n}_{\text{pred}}$.
Empirically, using more rendered images biases the PS prediction toward the current reconstruction and may cause optimization collapse, while fewer images reduce the prior quality, as analyzed in Sec.~\ref{sec:ablation}.

During this stage, SDM-UniPS is kept frozen and serves solely as a prior provider.
The normal prior is applied only to geometric normals derived from the SDF and its gradients, avoiding instability caused by inconsistencies in BRDF representations across networks.

The overall optimization objective is defined as
\begin{equation}
\label{eq:overall_loss}
\begin{aligned}
\mathcal{L} =\;& \mathcal{L}_{\text{rendering}}
+ \lambda_{\text{eikonal}} \mathcal{L}_{\text{eikonal}} \\
&+ \lambda_{\text{sp}} \mathcal{L}_{\text{sp}}
+ \lambda_{\text{mask}} \mathcal{L}_{\text{mask}} .
\end{aligned}
\end{equation}
with the photometric-stereo normal prior loss defined as
\begin{equation}
\label{eq:sp_loss}
\mathcal{L}_{\text{sp}} = \lVert \mathbf{n} - \mathbf{n}_{\text{pred}} \rVert_2^2 .
\end{equation}

Here $\mathcal{L}_{\text{rendering}}$ denotes the image reconstruction loss, $\mathcal{L}_{\text{eikonal}}$ is the Eikonal regularization, and $\mathcal{L}_{\text{mask}}$ enforces foreground constraints.
The weights are set to $\lambda_{\text{sp}}=0.1$, $\lambda_{\text{eikonal}}=0.1$, and $\lambda_{\text{mask}}=1$ in all experiments.

During boosted optimization, fast relighting and photometric-stereo inference are performed once per epoch to update $\mathbf{n}_{\text{pred}}$.
Within each epoch, the reconstruction is iteratively optimized using Eq.~\eqref{eq:overall_loss}, where $\mathcal{L}_{\text{sp}}$ is applied only to geometric normals.
This strategy enhances fine-scale geometric details while maintaining stable optimization.

\section{EXPERIMENTS}
\subsection{Experimental Setup}
For illumination approximation, SH encoding of order 5 and a four-layer MLP are used for ray fitting. A $3000 \times 1500$ HDR environment map is converted to directional illumination values through spherical interpolation. Monte Carlo estimates are used as supervision, with MSE as the training loss. For each environmental light, the ray batch size is 1024 and the MLP is trained for 1{,}000{,}000 steps on a single NVIDIA RTX 3090 GPU, taking about 2 hours.

\begin{figure}[t!]
\begin{minipage}[t]{1.0\linewidth}
  \centering
  \centerline{\includegraphics[width=8.5cm]{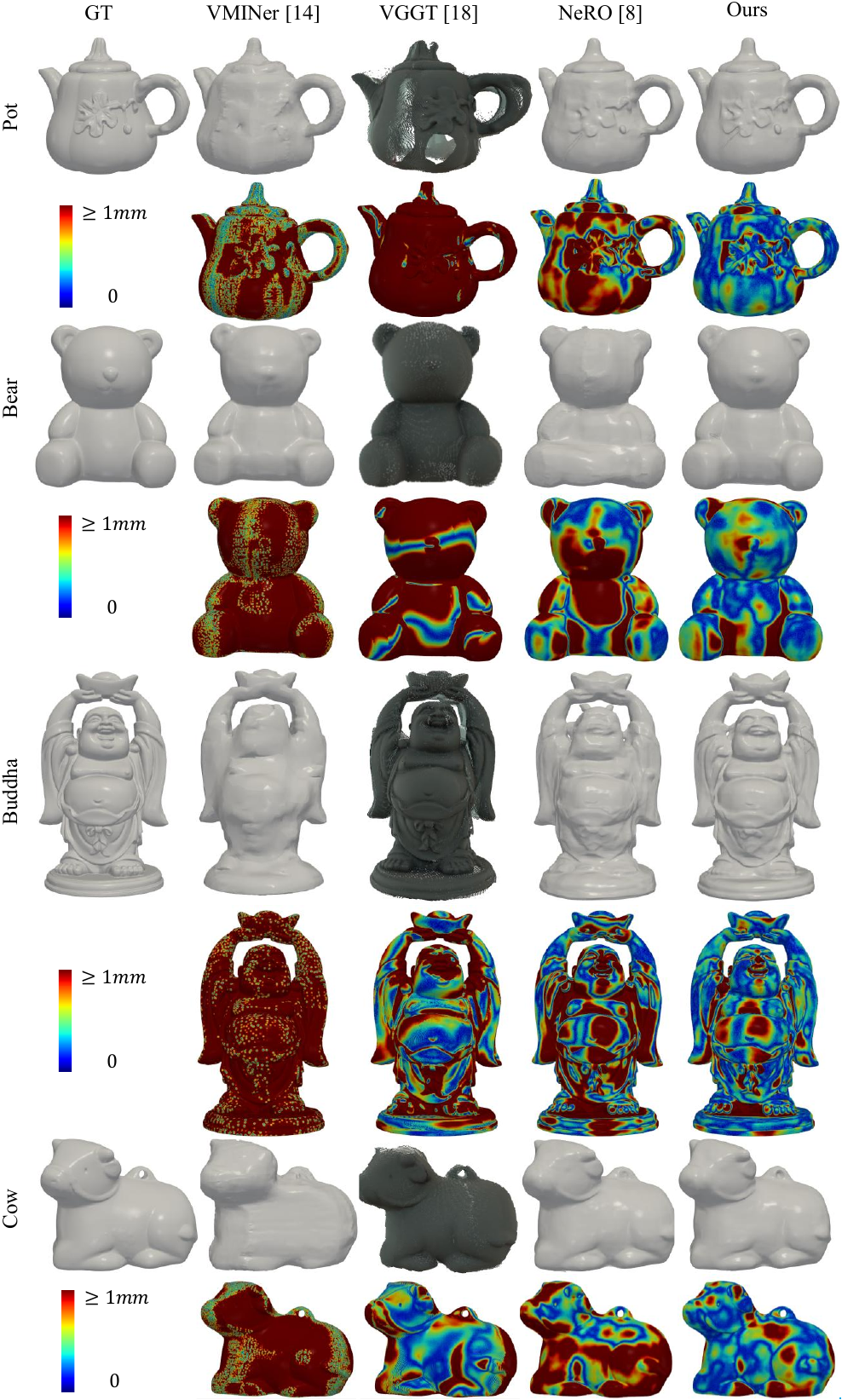}}
\end{minipage}
\caption{Qualitative results on synthetic dataset. Even and odd rows display the reconstructed shape and the corresponding error distributions measured by CD.}
\label{fig:syn_exp}
\end{figure}

\subsection{Comparison on Synthetic Datasets}
The proposed method is evaluated on a synthetic dataset constructed from four meshes (Pot, Bear, Buddha, and Cow) selected from DiLiGenT-MV~\cite{li2020multiview}, which serve as the ground-truth geometry. For each object, five views are rendered using Blender to simulate sparse multi-view capture.

\begin{table}[htbp]
  \centering
  \caption{Shape recovery quality comparison on different methods across various objects, measured by CD.}

  \label{tab:cd_comparison}
  \resizebox{\columnwidth}{!}{%
    \begin{tabular}{lcccc}
      \toprule
      \textbf{Object} & \textbf{NeRO}~\cite{Liu2023NeRO} & \textbf{VMiner}~\cite{vminer} &
      \textbf{VGGT}~\cite{wang2025vggtvisualgeometrygrounded} & \textbf{Ours} \\
      \midrule
      Pot       & 0.0079  & 0.0110  & 0.0853 & 0.0044   \\
      Bear      & 0.1238  & 0.1296  & 0.2280 & 0.1229   \\
      Buddha    & 0.0098  & 0.0154  & 0.0160 & 0.0054   \\
      Cow       & 0.2024  & 0.0160  & 0.0530 & 0.0183   \\
      \bottomrule
    \end{tabular}%
  }
  \noindent
  \makebox[\columnwidth][l]{%
    \footnotesize \textit{Note: Lower CD values indicate higher reconstruction accuracy.}
  }
\end{table}

The proposed approach is compared with three representative methods. NeRO~\cite{Liu2023NeRO} and VMINer~\cite{vminer} are NeRF-based reconstruction methods that produce explicit mesh geometry. VGGT~\cite{wang2025vggtvisualgeometrygrounded}, as a recent method, reconstructs point clouds from sparse viewpoints. Since VGGT outputs point clouds without surface normal attributes, the Chamfer Distance~(CD) is adopted as the evaluation metric for all methods. 

Table~\ref{tab:cd_comparison} reports the quantitative comparison, and \fref{fig:syn_exp} visualizes the reconstructed shapes and error distributions. The proposed method achieves the best CD on three out of four objects and consistently improves over the NeRO baseline. On Cow, VMINer obtains the lowest CD, while the proposed method remains substantially better than NeRO and VGGT. This result suggests that the photometric-stereo prior is beneficial in most tested cases but does not guarantee uniform superiority across all object geometries and appearance conditions. Qualitatively, the proposed method preserves more fine-scale surface details under sparse-view conditions, highlighting the effectiveness of incorporating photometric stereo priors into the reconstruction process.

\subsection{Real World Experiment}

\begin{figure}[htb]
\begin{minipage}[b]{1.0\linewidth}
  \centering
  \centerline{\includegraphics[width=8.5cm]{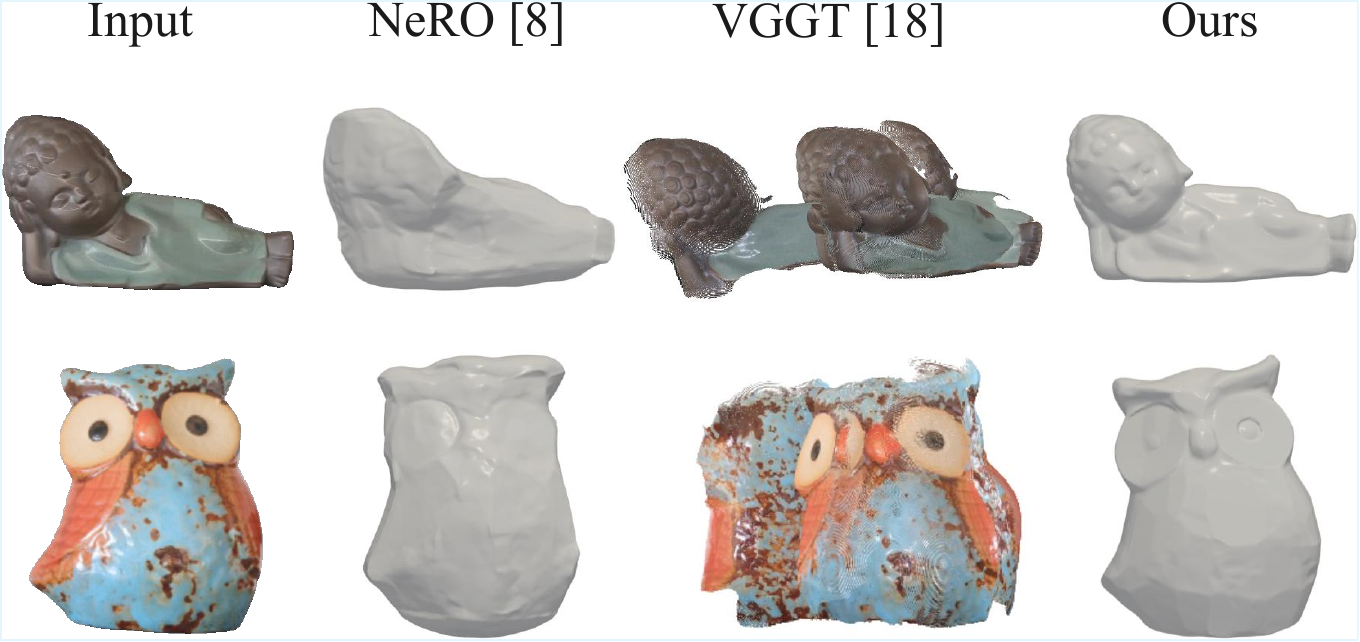}}
\end{minipage}
\caption{Comparison of shape recovery on real-captured data.}
\label{fig:real_exp}
\end{figure}

Fig.~\ref{fig:real_exp} presents qualitative comparisons with existing approaches on two real-world datasets. For each object, five views are captured and distributed approximately uniformly around the object. The reconstruction results indicate that MVS-based methods such as NeRO~\cite{Liu2023NeRO} suffer from a loss of fine geometric details under sparse-view settings. In addition, VGGT~\cite{wang2025vggtvisualgeometrygrounded} fails to produce plausible reconstructions, which is likely due to the presence of reflective surface appearance. In contrast, the proposed method, enhanced by photometric stereo priors, produces more visually consistent surface details in these qualitative examples.

\subsection{Ablation study}
\label{sec:ablation}
\begin{figure}[htb]
\begin{minipage}[b]{1.0\linewidth}
  \centering
  \centerline{\includegraphics[width=8cm]{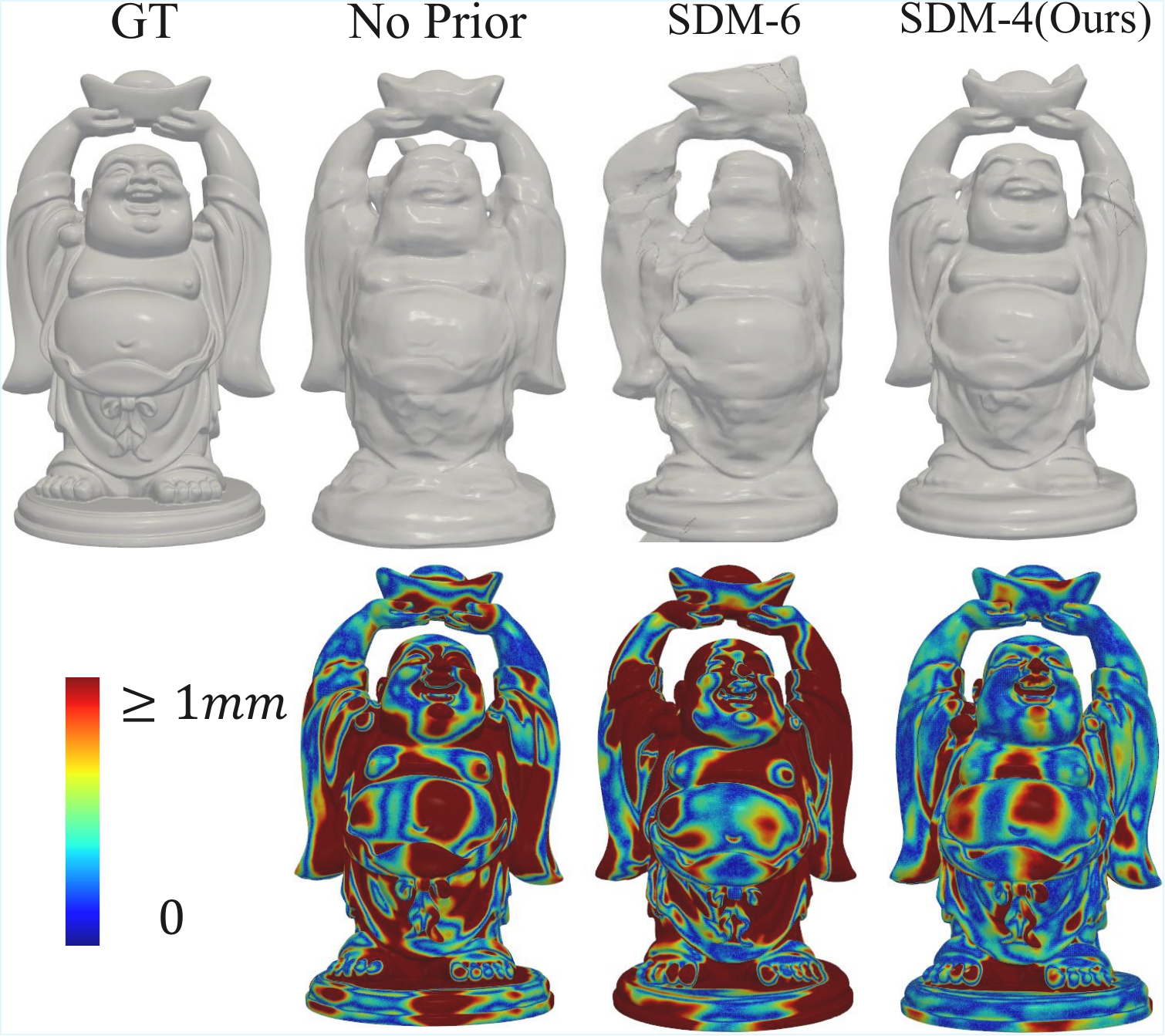}}
\end{minipage}
\caption{Ablation study. SDM-X denotes that X multi-light images are rendered during optimization. Top and bottom rows visualize the estimated meshes and the corresponding error distributions, respectively.}
\label{fig:ablation}
\vspace{10pt}
\end{figure}
Ablation studies are conducted to evaluate the effectiveness of the proposed normal prior and the influence of the number of rendered multi-illumination images. As shown in Fig.~\ref{fig:ablation}, removing the normal prior leads to less reliable fine-scale geometry recovery. Increasing the number of rendered images does not always improve the results, since the synthesized relit images depend on the geometry and reflectance estimated from sparse views. When these estimates are inaccurate, excessive relighting may introduce errors and bias the PS prediction toward the current reconstruction; thus, $K=4$ provides the most stable refinement and is used in our final model.

\section{CONCLUSION}
This paper presents a sparse-view 3D reconstruction framework that transforms standard MVS inputs into an MVPS-compatible setting through virtual multi-illumination rendering. By using pretrained photometric-stereo normals as priors, the proposed method improves fine-detail preservation under sparse-view conditions and achieves competitive accuracy on synthetic datasets. Qualitative real-world examples further suggest improved visual consistency over sparse-view baselines. The method still depends on the quality of the initial inverse-rendering results, since virtual relighting is synthesized from estimated geometry and reflectance. Therefore, the prior is most effective when the coarse shape and material estimates are reasonably reliable, and may be less effective when the initial reconstruction or BRDF estimation is severely inaccurate.

\section{Acknowledgement}
This work was supported by Hebei Natural Science Foundation Project No. 242Q0101Z, Beijing-Tianjin-Hebei Basic Research Funding Program No. F2024502017, National Natural Science Foundation of China (Grant No. 62472044, U24B20155, 62225601, U23B2052, 62136001), Beijing Major Science and Technology Project under Contract No. Z251100007125021, Beijing
Natural Science Foundation Project No. L242025. We thank openbayes.com for providing computing resources.

\bibliographystyle{IEEEbib}
\bibliography{strings,refs}
\end{document}